%% file: main.tex
\documentclass[10pt,twocolumn,letterpaper]{article}
\usepackage{cvpr}
\input{preamble}

\usepackage{dblfloatfix}
\usepackage{booktabs}
\usepackage{mathtools}
\usepackage{graphicx}
\definecolor{cvprblue}{rgb}{0.21,0.49,0.74}
\usepackage[pagebackref,breaklinks,colorlinks,allcolors=cvprblue]{hyperref}

\def\confName{CVPR}
\def\confYear{2027}

\title{Zoom Breaks Metric Depth:\\Zero-Shot Depth Models Read Scale from Content, Not from the Camera}
\author{Peter Zsoldos\\Department of Computer Science and Electrical Engineering\\Tampere University, Tampere, Finland\\{\tt\small peter.zsoldos@tuni.fi}}

\begin{document}
\twocolumn[{%
\renewcommand\twocolumn[1][]{#1}%
\maketitle
\begin{center}\centering
\includegraphics[width=\linewidth]{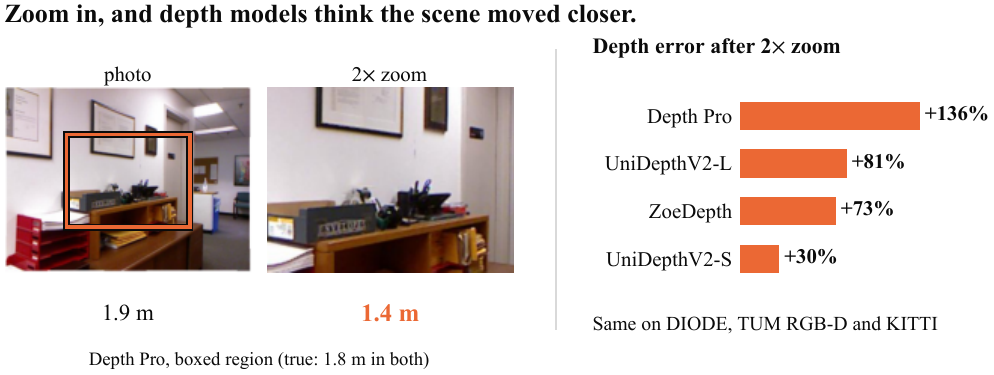}
\captionof{figure}{\textbf{A $2\times$ digital zoom changes the camera, not the scene, yet metric depth models place the scene closer.} Left: in an NYUv2 test image the boxed region stays at 1.8\,m after zooming, but Depth Pro moves it from 1.9\,m to 1.4\,m. Right: increase of the depth error (AbsRel) at $2\times$ on all 654 NYUv2 test images (no upsampling blur); it replicates on DIODE, TUM RGB-D and KITTI (\cref{sec:results}).}
\label{fig:overview}
\end{center}
\vspace{4pt}
}]
\input{sec/0_abstract}
\input{sec/1_intro}
\input{sec/2_related}
\input{sec/3_setup}
\input{sec/4_results}
\input{sec/5_discussion}

\input{sec/llm_statement}

{\small
\bibliographystyle{ieeenat_fullname}
\bibliography{main}
}
\end{document}

%% file: preamble.tex
\usepackage{cuted} 

\usepackage{currfile} 

\usepackage{caption} 



%% file: sec/0_abstract.tex
\begin{abstract}
Zero-shot metric depth models such as Depth Pro, MoGe and UniDepthV2 are designed to infer the camera from the image itself. We test this with digital zoom, the simplest change of camera, which multiplies the focal length but leaves every distance in the scene unchanged. On NYUv2 a $2\times$ zoom makes these models place the scene closer and raises their depth error by up to 136\%, and the effect replicates on DIODE, TUM RGB-D and KITTI. We account for the failures with a decomposition in which predicted depth scales with the model's own focal estimate divided by the zoom, times a content term. The camera term explains 73\% of the change in depth scale across 20 model--dataset pairs and predicts the behaviour of Depth Anything~3, which we added afterwards. It also separates failures that need different remedies: Depth Pro's focal estimate lags the zoom, and the true focal length largely repairs it; UniDepthV2's depth does not follow its own focal estimate; and MoGe tracks the zoom on standard NYUv2 images but not on other image sources. Neither un-zooming the input nor a geometric calibrator is a general training-free fix. The issue is not hypothetical, since 7--32\% of 5{,}000 phone photos we examined are digitally zoomed, and Google Pixel phones store the focal length of the unzoomed image, which the reference loaders of Depth Pro and COLMAP then read. We study the crop-and-resize zoom that phones apply, on four public datasets from six cameras; we have no zoomed photos with measured depth.
\end{abstract}

%% file: sec/1_intro.tex
\section{Introduction}
\label{sec:intro}

A metric depth model turns one photograph into distances in metres. The latest zero-shot models do this without being told the camera: Depth Pro~\cite{bochkovskii2025depthpro} predicts the field of view with a dedicated head, UniDepth~\cite{piccinelli2024unidepth,piccinelli2025unidepthv2} infers a camera embedding, and MoGe-2~\cite{wang2025moge2} recovers the focal length from its predicted point map. Inferring the camera is what lets these models be used on any phone photo, video frame or robot image, and it is the reason their depths should be trustworthy in metres rather than only up to scale.

Single-image metric depth has an inherent ambiguity: an object of size $S$ at depth $Z$ seen with focal length $f$ spans $fS/Z$ pixels, so apparent size constrains only $f/Z$~\cite{hartley2004mvg}. A model that truly estimates the camera resolves this ambiguity from geometric cues such as vanishing lines and perspective foreshortening. A model that has instead learned typical sizes and typical cameras resolves it from content: things that look big are close.

\textbf{Digital zoom separates the two.} Cropping the centre of an image and resizing it back is the most common camera change in practice: phones zoom digitally between their lenses, tracking and detection pipelines crop regions of interest, and video is cropped to new aspect ratios. It multiplies the focal length by the zoom factor $z$ and leaves every depth unchanged (\cref{fig:overview}, left). A model that estimates the camera should report a $z$ times longer focal length and the same depths. A model that reads depth from apparent size should shrink every depth by up to $1/z$, since everything now looks $z$ times larger.

\textbf{What we find.} We ran this test on eight metric depth models, all 654 NYUv2 test images, all 325 indoor images of a second camera (DIODE), 525 frames from three more cameras (TUM RGB-D), 697 street images from a driving camera (KITTI) and real phone photos. Every test followed a decision rule written down before it was run.
\begin{itemize}
\item \textbf{Most models place a zoomed scene closer.} A $2\times$ zoom raises AbsRel by $+136\%$ for Depth Pro, $+73\%$ for ZoeDepth and $+30$--$81\%$ for UniDepthV2. The error is in the scale, not the shape, and it is not explained by upsampling blur or by the harder centre region (\cref{sec:break}).
\item \textbf{One equation sorts the failures.} Predicted depth scales by the model's focal tracking divided by the zoom, times a content term (\cref{eq:decomp}); the camera term explains 73\% of the scale change across 20 model--dataset pairs. Depth Pro fails in the camera term (focal $1.5\times$ at $2\times$; the true focal length removes 88\% of its error), UniDepthV2-L on NYUv2 in the content term (its focal follows the zoom, its depth does not), and MoGe's camera tracks the zoom only on familiar images: on another release of the same scenes MoGe-2's error rises by 98\% (\cref{sec:classes,sec:fragile}).
\item \textbf{The shape of the zoom response tells whether a model can be corrected from one image.} ZoeDepth and Depth Anything~V2 follow a power law, so a single image cannot reveal how zoomed it is. Depth Pro bends, and one further zoom reveals whether its input was already zoomed (\cref{sec:classes}).
\item \textbf{Phones know the zoom but record it inconsistently.} In 5{,}000 phone photos, 7--32\% are digitally zoomed. iPhones store the zoomed focal length; Google Pixels store the unzoomed one, which the reference loaders of Depth Pro and COLMAP then read. Whether this makes real photos come out closer we could not establish: the phone's focus distance is too coarse a reference, and a gap seen on one Pixel model did not replicate on three others (\cref{sec:wild}).
\end{itemize}
Neither of two training-free fixes is general: un-zooming the input into a canvas of the original field of view repairs only the models that read distance from apparent size, and a geometric calibrator sees the zoom on indoor images but is no substitute for the true focal length (\cref{sec:fix}). Other content cues move metric scale too: where a crop is taken (up to 16\%) and one pasted familiar object (up to 12\%; \cref{sec:content}).

\textbf{Contributions.} (i) A data-free test of camera understanding in metric depth models, with controls for blur and region, applied to eight models. (ii) A decomposition of the zoom response into a camera term and a content term, which accounts for 73\% of the depth-scale change across 20 model--dataset pairs and sorts the failures into three kinds, and a zoom-response analysis that separates models that can be corrected from a single image from those that cannot. (iii) Practical rules: which models the true focal length repairs, a survey of how phones record it, and a one-line fix for a loader bug that affects zoomed Android photos.

\noindent\textbf{Scope.} The evidence spans eight models from three families of camera handling and four datasets recorded with six cameras (2{,}201 images, indoor and street), and each prediction was written down before it was tested. The ambiguity between focal length and distance is old. We show that models built to resolve it fail even where the cue is available (a geometric calibrator recovers the zoom on the same indoor images, \cref{sec:results}), and that they fail in three ways that need different fixes.

%% file: sec/2_related.tex
\section{Related work}
\label{sec:related}

\paragraph{Zero-shot metric depth.}
Relative-depth models~\cite{ranftl2022midas,yang2024depthanythingv2} sidestep scale altogether.
Metric models must resolve the focal--depth ambiguity of a single pinhole image~\cite{hartley2004mvg}: an object of size $S$ at depth $Z$ seen with focal length $f$ spans $fS/Z$ pixels, so only the ratio $f/Z$ is constrained by apparent size.
Existing models handle this ambiguity in three ways.
\emph{Camera-given} models take intrinsics as input, either by mapping images to a canonical camera~\cite{yin2023metric3d,hu2024metric3dv2} or by embedding the camera~\cite{guizilini2023zerodepth}.
\emph{Camera-inferring} models estimate the field of view jointly with depth: Depth Pro~\cite{bochkovskii2025depthpro} uses a dedicated FoV head, UniDepth~\cite{piccinelli2024unidepth,piccinelli2025unidepthv2} a self-prompting camera module, and MoGe-2~\cite{wang2025moge,wang2025moge2} recovers the focal length from an affine-invariant point map.
\emph{Camera-implicit} models~\cite{bhat2023zoedepth,yang2024depthanythingv2} regress metric depth directly, with the training cameras baked into their weights.
DMD~\cite{saxena2023dmd} conditions on field of view and augments it synthetically, and DAC~\cite{guo2025dac} extends perspective models to fisheye and 360$^\circ$ cameras.
Our study covers all three families and asks a narrower question: what happens when the \emph{same} scene is seen through a narrower field of view?

\paragraph{Robustness of depth estimation.}
Robustness benchmarks perturb appearance with corruptions or procedurally perturb scenes.
The closest is PDE~\cite{nugent2025pde}, which includes a synthetic dolly zoom.
Its errors are computed after scale(-and-shift) alignment to the ground truth, which removes exactly the metric-scale error we study, and it does not test whether predicted intrinsics follow the change.
Scale collapse in open-domain scenes was recently traced to training data~\cite{xiangli2026metricscenes}.

\paragraph{Intrinsics under cropping and resizing.}
Kim and Lee~\cite{kim2026cropresize} show that pipelines which crop or resize images but pass \emph{stale} intrinsics to camera-given models bias their depth, and propose a trained mismatch-aware module.
We confirm this failure in larger form (stale intrinsics are the worst setting we test), but our focus is complementary.
We study models that \emph{infer} the camera, and we show that they fail even when no stale metadata is involved.
We also show that correct intrinsics do not repair every model.
Single-image calibrators~\cite{zhu2023wildcamera,jin2023perspectivefields,veicht2024geocalib} estimate intrinsics from scene geometry; WildCamera~\cite{zhu2023wildcamera} explicitly models crop and resize effects.
We use GeoCalib~\cite{veicht2024geocalib} as a probe of how much camera information an image actually contains, and test it as a training-free correction.

\paragraph{Preprocessing as a hidden variable.}
Seemingly innocuous preprocessing choices are known to change conclusions: aliased resizing shifts FID~\cite{parmar2022cleanfid}, and the train--test discrepancy in apparent object size under random-resized crops shifts classification accuracy~\cite{touvron2019fixres}.
Digital zoom is the metric-depth analogue of the latter.
It changes the apparent size of everything in the frame without changing any distance.

%% file: sec/3_setup.tex
\section{Digital zoom as a controlled camera change}
\label{sec:setup}

\paragraph{Geometry.}
Let an image $I$ have pinhole intrinsics $K=\begin{psmallmatrix} f & 0 & c_x\\ 0 & f & c_y\\ 0&0&1\end{psmallmatrix}$.
A centered crop by factor $z\ge1$ followed by resizing to the original resolution produces an image $I_z$ of the same scene.
Its intrinsics are $K_z$, with focal $f_z = z f$ and the principal point mapped accordingly.
Crucially, \emph{every visible point keeps its depth}: $D_z(\mathbf{u}) = D(\mathbf{u}/z + \mathbf{o})$, where $\mathbf{o}$ is the crop offset.
A metric depth model that understands the camera must therefore (i) report $f_z \approx z f$ and (ii) predict the same depths on the overlapping region.

\paragraph{One equation for every model.}
Metric depth from one image is, in effect, size-prior reasoning: content believed to be $S$ metres across that spans $p$ pixels lies at $Z=\hat f S/p$. Zoom leaves $S$ and $Z$ unchanged and multiplies $p$ by $z$. A model whose focal estimate changes by $r(z)=\hat f(z)/\hat f(1)$ therefore scales its depths by
\begin{equation}
s(z) \;=\; \frac{r(z)}{z}\;q(z),
\label{eq:decomp}
\end{equation}
where $q(z)=1$ if its reading of the content is unchanged; correct camera handling gives $r(z)=z$ and $s(z)=1$. The \emph{camera term} $r(z)/z$ measures the camera head, the \emph{content term} $q(z)$ everything else ($q\neq1$: depths inconsistent with the model's own camera estimate). A model without a camera estimate behaves as if $r(z)=z^{1-\gamma}$, so $s(z)=z^{-\gamma}$ ($\gamma=1$: apparent size alone). We measure $s$ on the region visible at both zoom levels.

\paragraph{Protocols.}
We use two zoom protocols that separate the camera change from image quality.
\emph{Upsampled zoom} crops and resizes back to $640\times480$, as a phone does.
This mixes the camera change with interpolation blur.
\emph{Blur-free zoom} renders every zoom level at the same $320\times240$ resolution: zoom $1\times$ downsamples the full frame, and zoom $2\times$ uses the crop at native resolution.
Pixel sharpness is therefore constant across zoom levels, and only the field of view changes. Under the pinhole model, the $2\times$ level is exactly what a camera with twice the focal length and the same pixel pitch would record. Blur-free zoom is therefore a real change of camera, not a simulation, although it omits lens distortion, depth of field and phone processing.
Ground-truth depth is cropped and resized with nearest-neighbor sampling, and true intrinsics are transformed analytically.

\paragraph{Data.}
Metric evaluation uses all 654 images of the NYUv2~\cite{silberman2012nyu} test split (Eigen split~\cite{eigen2014depth}; valid depth in $(0,10]$\,m) with its known Kinect intrinsics, in both protocols.
The content cues of \cref{sec:content} and the stale-intrinsics test were run earlier on 150 of these scenes from a second public release of NYUv2 (distributed with GeoNet~\cite{qi2018geonet}). Its images show the same geometry as the standard ones but differ pixel by pixel (standard deviation 9.8 grey levels). We label those results as such and use the difference itself as a test in \cref{sec:fragile}.
As a second camera, we use DIODE~\cite{vasiljevic2019diode} val: all 325 indoor and 100 outdoor images, with laser-scanned depth up to 80\,m. We do not use its stated intrinsics, because every model and GeoCalib estimate a 1.1--1.4$\times$ longer focal length. For focal tracking on a different camera and on outdoor content, we use Mip-NeRF\,360~\cite{barron2022mipnerf360} (72 images, 8 per scene), with COLMAP~\cite{schoenberger2016colmap} intrinsics as reference.
Here every zoom level is downsampled to 512 pixels wide, so no level is upsampled.

\paragraph{Models.}
Camera-inferring: Depth Pro~\cite{bochkovskii2025depthpro}, MoGe-2 (ViT-L)~\cite{wang2025moge2}, MoGe-3 (ViT-L, without its refinement stage), UniDepthV2 (ViT-S and ViT-L)~\cite{piccinelli2025unidepthv2}, the multi-view model VGGT~\cite{wang2025vggt} run on single images (focal only), and, added last, Depth Anything~3 (nested giant-large)~\cite{lin2025da3}.
Camera-implicit: ZoeDepth-NYU~\cite{bhat2023zoedepth} (trained on NYU, an in-domain reference) and Depth Anything V2 Metric-Indoor (ViT-S; ViT-L as well on TUM RGB-D and KITTI)~\cite{yang2024depthanythingv2}.
Calibrator probe: GeoCalib~\cite{veicht2024geocalib}.
All models are used with their official weights and inference code at default settings.

\paragraph{Metrics.}
We report AbsRel on metric (unaligned) depth, the \emph{focal-tracking ratio} $r(z)=\mathrm{median}_i\,\hat f_i(z)/\hat f_i(1)$ (ideal $r(z)=z$), and AbsRel after per-image median scaling (\emph{oracle scale}).
The oracle-scale error separates errors in the global scale from errors in the shape of the depth map.
To rule out that center regions are simply harder, we also evaluate the $1\times$ prediction restricted to the region each crop covers (\emph{same-region control}).
Confidence intervals are 95\% bootstrap intervals over images. The supplementary material gives protocol details, every number with its interval, the list of preregistered tests with their outcomes, and the test as a short model-agnostic script (\texttt{zoomtest.py}) that reproduces our numbers.

%% file: sec/4_results.tex
\section{Results}
\label{sec:results}

We first establish the failure (\cref{sec:break}), then trace it to the camera estimate (\cref{sec:focal,sec:intrinsics,sec:fragile}), ask what can repair it (\cref{sec:fix,sec:classes}), and finally look for it in real photos and in other content cues (\cref{sec:wild,sec:content}).

\subsection{Digital zoom breaks metric depth}
\label{sec:break}

\input{fig/tab_zoom}

\Cref{tab:zoom} shows the main result on all 654 NYUv2 test images. A phone-style $2\times$ zoom (crop and upsample) raises AbsRel by $+142\%$ [132, 152] for Depth Pro, $+108\%$ [99, 118] for ZoeDepth, $+34\%$ [26, 42] for UniDepthV2-S and $+90\%$ [80, 100] for UniDepthV2-L (image-bootstrap 95\% intervals, 1{,}000 resamples), all above the $+30\%$ threshold we set in advance for calling the effect real. MoGe-2 and MoGe-3 do not degrade ($+5$--$6\%$); we return to them in \cref{sec:fragile}. Depth Anything~V2 Metric-Indoor is already mis-scaled at $1\times$ (AbsRel 0.22 upsampled, 0.34 at the blur-free $320{\times}240$ resolution), above the 0.2 limit we set for reading its zoom effect, so we report only how its scale moves.

\textbf{It is not upsampling blur.} An upsampled crop is blurrier than the original, and blur alone could change a depth estimate. In the blur-free protocol, every zoom level is rendered at the same $320{\times}240$ resolution, so the $2\times$ input is as sharp as the $1\times$ input. The degradation stays: $+136\%$ [126, 148] for Depth Pro, $+73\%$ [65, 81] for ZoeDepth, $+81\%$ [72, 90] for UniDepthV2-L and $+30\%$ [23, 37] for UniDepthV2-S.

\textbf{It is not the region.} A centre crop shows a different part of the scene, which could be harder. Evaluating the $1\times$ prediction only on the region the $2\times$ crop covers makes the effect larger, not smaller: $+165\%$ [150, 182] for Depth Pro, $+88\%$ [79, 99] for ZoeDepth and $+41\%$ [32, 49] for UniDepthV2-S (95\% bootstrap intervals over images).

\textbf{It is the scale, not the shape.} After per-image median scaling, the $2\times$ error is no worse than the $1\times$ error for every model (oracle column): the zoomed depth maps have the right shape and the wrong size. On the shared region, Depth Pro and ZoeDepth shrink the predicted depth to $0.76\times$ and $0.65\times$ on almost every image, and Depth Anything~V2 Metric to $0.54\times$, close to the $0.5\times$ of a model that reads distance from apparent size alone. UniDepthV2-L is different: it moves the zoomed scene slightly \emph{farther} ($1.07\times$), so its zoom error is a scale error in the opposite direction (\cref{sec:intrinsics}).

\textbf{A second camera.} On all 325 DIODE indoor images, with the same blur-free protocol, the effect is larger and broader than on NYUv2. We predicted in advance a rise of at least $+30\%$ for four of the models with a usable $1\times$ error (AbsRel $<0.3$). All six rise: UniDepthV2-L by $+112\%$, MoGe-2 and MoGe-3 by $+99$--$100\%$, Depth Pro by $+71\%$, DA-V2 by $+46\%$ and UniDepthV2-S by $+40\%$ (all 95\% intervals above $+23\%$; ZoeDepth, $1\times$ AbsRel 0.31: $+47\%$). Six models place the zoomed scene closer (median depth ratio 0.63--0.76 on the same region, closer on 82--97\% of images), and the camera-inferring ones barely track the zoom here (focal ratio 1.19--1.24). Depth Pro is the exception: on this camera its focal estimate follows the zoom ($1.94\times$) and its median scale is unchanged (ratio 1.02), so its larger error comes from the shape of the depth map rather than its scale (supplementary). Outdoors, zoom changes the error by only 6--10\%, but there the models are already far off at $1\times$ (AbsRel 0.35--2.2), so the outdoor test has little power.

\textbf{Three more cameras.} TUM RGB-D~\cite{sturm2012tum} adds 525 frames from three Kinect units (freiburg1, 2 and 3; published calibration, images undistorted, depth up to 10\,m; five sequences). We predicted a rise of at least $+30\%$ for five of the models with a usable $1\times$ error; it held for four of six: UniDepthV2-S $+133\%$, Depth Pro $+91\%$, MoGe-3 $+89\%$ and MoGe-2 $+78\%$ (intervals above $+72\%$). UniDepthV2-L ($+23\%$, interval $+14$ to $+32\%$) and ZoeDepth ($+29\%$) rise, but less than predicted, so the prediction fails by one model. Every usable model rises in the pooled data, and in 28 of the 30 model--sequence cells. The two DA-V2 metric-indoor models have no usable $1\times$ error here (AbsRel 0.33--0.39) and their error \emph{falls} with zoom ($-41\%$, $-29\%$): they place the scene too far at $1\times$, so moving it closer helps by accident. The depth map is not registered to the colour image, which adds the same error at both zoom levels.

\textbf{An outdoor driving camera.} The earlier outdoor evidence was thin (DIODE outdoor, where $1\times$ errors were already large). KITTI~\cite{geiger2013kitti} gives 697 street images of the Eigen test split with LiDAR depth up to 80\,m; we use its published intrinsics and the same blur-free protocol. We predicted a rise of at least $+30\%$ for three or more models with a usable $1\times$ error (AbsRel below 0.3), after checking that Depth Pro and UniDepthV2-L reach that error at $1\times$ (0.18 and 0.12, so the images and depths are paired correctly). Five models are usable and all five clear the bar: UniDepthV2-L $+171\%$, UniDepthV2-S $+116\%$, MoGe-2 $+71\%$, MoGe-3 $+70\%$ and Depth Pro $+38\%$ (every interval above $+30\%$). Their median depth falls at $2\times$ for 96--100\% of images, the same direction as indoors. MoGe-2 and MoGe-3, which pass on the standard NYUv2 images, fail here: their focal estimate grows by only $1.5\times$. The three indoor-trained models (ZoeDepth, DA-V2 metric-indoor) have no usable error on a street and are not read. Three outdoor-trained models miss our usable-error gate and are in the supplementary material. The newest family, Depth Anything~3 (metric nested model~\cite{lin2025da3}), tested afterwards under a preregistered rule, fails as well: $+40\%$ [33, 48] on NYUv2 and $+52\%$ [48, 56] on KITTI, with focal ratios of $1.84$ and $1.08$; \cref{eq:decomp} predicts its depth scale out of sample ($q=1.00$ and $1.08$).

\subsection{One equation accounts for the failures}
\label{sec:classes}

\begin{figure}[t]
  \centering
  \includegraphics[width=\linewidth]{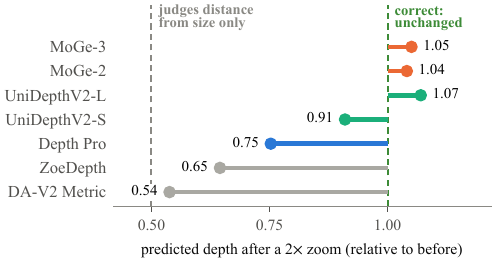}
  \caption{\textbf{What a $2\times$ zoom does to predicted depth.} Median predicted depth of the same scene region after a $2\times$ zoom, relative to before, on the 654 NYUv2 test images. A model that understands the camera stays at 1 (green line); a model that judges distance from apparent size alone halves it (grey line). The full zoom curves are in the supplementary material.}
  \label{fig:zoomresp}
\end{figure}

\textbf{The decomposition accounts for the failures.} Across all 20 combinations of the five camera-inferring models and four datasets, the camera term of \cref{eq:decomp} alone explains 73\% of the variance of the log depth scale at $2\times$ (median $q=1.05$; post hoc). It holds along the whole zoom curve: from $1.19\times$ to $2\times$, $q$ stays within $\pm15\%$ at 19 of 20 model--zoom points on NYUv2 (preregistered; exception: UniDepthV2-S at $2\times$). It also holds image by image, as we then preregistered: on NYUv2 the per-image slope of $\log s$ on $\log(r/2)$ is $1.26$ for Depth Pro and $0.87$--$0.89$ for MoGe-2/3 ($p<10^{-25}$), but $0.16$ for UniDepthV2, whose depth barely follows its own focal estimate. The behaviours of \cref{sec:focal,sec:intrinsics,sec:fragile} are thus regions of the $(r,q)$ plane. In a \emph{camera-head failure}, $r<z$ and $q\approx1$ (Depth Pro on NYUv2, $q=1.005$; all five models on KITTI, $q=1.01$--$1.05$). In a \emph{content-head failure}, depth ignores the camera estimate (UniDepthV2-L on NYUv2: $r=1.90$, $q=1.13$; on Mip-NeRF\,360 its camera estimate also lags, $r=1.31$). MoGe's camera tracks the zoom only on familiar images ($r=2.07$ on NYUv2, $1.24$ on DIODE). Camera-free models follow $s=z^{-\gamma}$ ($\gamma=0.62$ ZoeDepth, $0.89$ DA-V2). All cells are in the supplementary material.

How a model responds to zoom tells whether the zoom can be undone from the image alone. We zoomed each of the 654 NYUv2 images in five steps of $2^{1/4}$ (blur-free) and measured the predicted median depth of the region visible at every step (\cref{fig:zoomresp} shows the $2\times$ end point; the full curves are in the supplementary material). A camera-aware model would keep it constant, and the MoGe models nearly do ($1.04$--$1.05$ at $2\times$). ZoeDepth and Depth Anything~V2 Metric follow a power law: predicted depth scales as $z^{-0.63}$ and $z^{-0.90}$, the local slope is the same at every starting zoom (as we predicted), and Depth Anything~V2 is close to a model that reads distance from apparent size alone. Depth Pro bends: it keeps the scale over small zooms and then collapses (local slope $+0.36$ at $1\times$, $-1.00$ at $1.68\times$), as its focal estimate saturates ($1.46\times$ at $1.68\times$, $1.51\times$ at $2\times$; curves in the supplementary material). For a power-law model, a further, known zoom carries no information about how zoomed the input already was (AUC $0.54$--$0.59$ for telling unzoomed from $1.68\times$ inputs by the local slope), so no single-image correction can exist. For Depth Pro it carries almost all of it (AUC $0.99$): zooming an image once more and watching how the prediction moves reveals whether the input was already zoomed. It does not reveal by how much: a preregistered self-calibration that reads the existing zoom from this slope and undoes it recovers only 33\% of the error at $1.68\times$ and costs 11\% at $1\times$ (given the true zoom, the same correction recovers 83\%).

When the zoom is known, the power law itself can correct models that cannot take intrinsics, but only if its exponent is measured well. Our preregistered version fits the exponent on the first 20 test images and fails for ZoeDepth: those images give a steeper exponent than the full set, so the correction overshoots and the $2\times$ error rises from 0.277 to 0.381. On random 20-image sets (exploratory) it removes a median 70\% of the error.
\subsection{The camera estimate does not follow the zoom}
\label{sec:focal}

\begin{figure}[t]
  \centering
  \includegraphics[width=\linewidth]{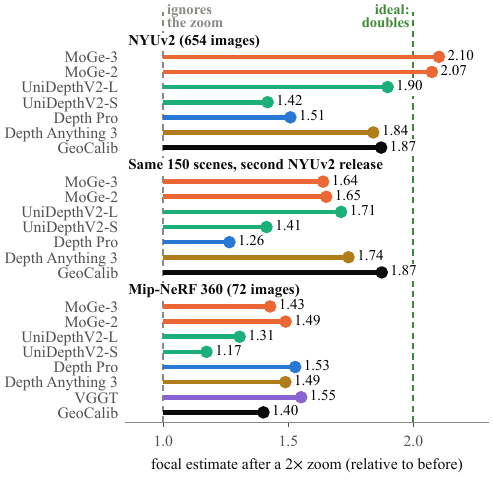}
  \caption{\textbf{Does the camera estimate follow the zoom?} Each model's focal estimate after a $2\times$ zoom, relative to its estimate before, with the same models in every group (VGGT, a multi-view model, only on Mip-NeRF\,360). A model that understands the zoom doubles it (green line); one that ignores the zoom stays at 1 (grey line). The middle group repeats the NYUv2 test on 150 of the same scenes from a second public release whose pixels differ slightly (\cref{sec:fragile}): MoGe-2 and MoGe-3 then no longer double their estimates. Full curves are in the supplementary material.}
  \label{fig:focal}
\end{figure}

If the models understood the zoom, their focal estimates would double. They rise by only about half as much: at $2\times$ the focal ratio is $1.4$--$1.6$ for Depth Pro, MoGe-2, MoGe-3, Depth Anything~3 and VGGT~\cite{wang2025vggt} on Mip-NeRF\,360 and $1.2$--$1.3$ for UniDepthV2 (\cref{fig:focal}), and $1.4$--$1.5$ on NYUv2 (\cref{tab:zoom}). For these models the shortfall matches the depth error: a model that reports $r(z)$ instead of $z$ overestimates closeness by roughly $z/r(z)$. Two exceptions show that following the zoom is not enough: on NYUv2 UniDepthV2-L tracks it ($1.90$) but its depth scale drifts outward (\cref{sec:intrinsics}), and MoGe tracks it only on standard NYUv2 images (\cref{sec:fragile}).

\textbf{Is the zoom visible at all?} A single image cannot always reveal its own focal length. We ran GeoCalib~\cite{veicht2024geocalib}, a calibrator that fits the camera to vertical lines and vanishing points, on the same inputs. On the 654 NYUv2 images it tracks the zoom closely ($r(2)=1.87$; median focal error 7\% at $1\times$ and 11\% at $2\times$). On Mip-NeRF\,360 it under-tracks too ($r(2)=1.40$). Our rule, fixed before the experiment, was that a tracking calibrator on clean zoom would show that the depth models ignore available evidence. This holds for indoor scenes with straight lines, and not for object-centric outdoor scenes, where part of the failure is the inherent single-image ambiguity.

\subsection{Do correct intrinsics repair it?}
\label{sec:intrinsics}

If a failure sits in the camera estimate, giving the model the true camera should repair it, and camera-inferring models can be given it (last column of \cref{tab:zoom}). With the correct crop-adjusted intrinsics, Depth Pro's $2\times$ error drops from 0.273 to 0.134, removing 88\% [85, 92] of the zoom degradation: its failure is in the camera head. For UniDepthV2 the true intrinsics do not help (S: 0.164 $\to$ 0.155; L: 0.157 $\to$ 0.159), and for UniDepthV2-L this is not because its camera estimate is wrong: its focal ratio is $1.90$, close to the ideal 2, yet its depth scale moves outward and its error doubles, with or without the true camera. Its zoom error lies after the camera estimate, in how the depth head combines the camera with content. Passing the \emph{stale} intrinsics of the uncropped image, a common pipeline bug~\cite{kim2026cropresize}, is the worst setting of all (on 60 scenes of the GeoNet release: 0.264 / 0.425 / 0.462 for UniDepthV2 / MoGe-2 / Depth Pro).

\subsection{A pass that depends on the image source}
\label{sec:fragile}

A model can also track the zoom on some images and not on others. MoGe-2 and MoGe-3 pass the zoom test on the standard NYUv2 images: their focal estimates double and the error does not rise (\cref{tab:zoom}). The pass does not carry over to other images of the same kind. On DIODE indoor scenes their $2\times$ error doubles and they place the zoomed scene closer (\cref{sec:break}), and on Mip-NeRF\,360 their focal estimates grow by only $1.4$--$1.5\times$.

The sharpest case is NYUv2 itself. 150 of the 654 test scenes are also distributed with GeoNet~\cite{qi2018geonet}. The two copies are geometrically identical and have the same global colour, but individual pixels differ (standard deviation 9.8 grey levels). On the standard copy MoGe-2's $2\times$ error does not change; on the GeoNet copy it nearly doubles ($+98\%$), because its focal estimate no longer follows the zoom (ratio $1.65$ instead of $2.07$; MoGe-3: $1.64$ instead of $2.10$). Depth Pro is affected in the same direction but less, and ZoeDepth, which has no camera estimate, hardly at all.

We tested in advance whether the finest spatial-frequency band, where most of the difference lies, is the cause. It is not: removing that band from the GeoNet copy (Gaussian, $\sigma=1$\,px) leaves the failure in place ($+91\%$, focal ratio $1.70$), and adding the GeoNet copy's fine band to the standard copy only slightly weakens the pass ($+11\%$, $1.94$). Random noise of the same energy changes nothing ($0\%$, $2.09$), and a 50/50 blend of the two copies falls in between ($+41\%$, $1.87$). The failure therefore depends on structured pixel differences that are invisible to the eye and are not simply the finest band; we did not isolate them further. Whatever their origin, the practical point is clear: a model that passes a camera test on one copy of a benchmark can fail it on another copy of the same scenes, so a pass is a property of the model and the image source together.

\subsection{Are there training-free fixes?}
\label{sec:fix}

When the true focal length is unavailable, the zoom could be undone in the input or estimated from the image; neither is a general fix.

\textbf{Un-zooming the input.} When the zoom ratio $z$ is known (phones record it), the zoomed image can be shrunk by $1/z$ and placed back into a canvas of the original field of view, so that its content regains its true angular size. We chose the canvas fill (black, reflected, edge-replicated or blurred) on the first half of the 654 NYUv2 images and report it on the second half, as written down in advance. The best fill, black, removes the zoom degradation of the two models that read depth from apparent size (ZoeDepth 114\%, DA-V2 metric 72\%), but not of the models that estimate the camera: Depth Pro $-1\%$, UniDepthV2-S 14\%, UniDepthV2-L $-13\%$. It fails our preregistered rule (at least 50\% for most models). The split mirrors the two kinds of camera blindness in \cref{sec:classes}: a canvas restores apparent size, which helps a model that reads distance from it, but the empty surround misleads a model that infers the field of view from the whole frame.

\textbf{A geometric calibrator.} On indoor scenes the zoom is visible to a geometric calibrator, so an obvious training-free fix is to take the focal length from one. It is not a general fix. Feeding GeoCalib's focal length to the models as intrinsics (blur-free, 654 images) recovers 54\% [48, 60] of Depth Pro's zoom degradation ($2\times$ error 0.273 $\to$ 0.187), but only 22\% and 12\% for UniDepthV2-S and -L, short of the rule we fixed in advance (at least 50\% for two of the three models that degrade). It also costs accuracy when there is no zoom: GeoCalib's focal length is less accurate than the models' own at $1\times$ (median error 7\%, against 0.6\% for Depth Pro), and the $1\times$ error rises by 44\% for Depth Pro and by 22--30\% for MoGe-3 and MoGe-2. Depth Pro's own estimate is telling: within 0.6\% of the Kinect focal length at $1\times$ but 24\% short at $2\times$, as expected from a camera prior learned for familiar views rather than a measurement. The fix that works is the true focal length, which phones often record (\cref{sec:wild}): it removes 88\% [85, 92] of Depth Pro's degradation. For UniDepthV2 no intrinsics we tried help, because its error is not in the camera estimate (\cref{sec:intrinsics}).

\subsection{Zoom in the wild}
\label{sec:wild}

These failures matter in practice because digital zoom is common: in 5{,}000 photographs from twelve phone models on Wikimedia Commons~\cite{wikimediacommons}, the EXIF tag \texttt{DigitalZoomRatio} marks 9--32\% of iPhone photos and 7--16\% of Google Pixel photos as digitally zoomed (median zoom 1.6--4.3$\times$). The phones disagree on what the focal length in the file means. iPhones write the zoomed, 35-mm-equivalent focal length (602 of 603 zoomed photos). Google Pixels write the focal length of the unzoomed lens (129 of 130), and Samsung phones do either (22 of 35). Common tools read only the 35-mm-equivalent tag: Depth Pro's reference image loader converts it to pixels, and COLMAP~\cite{schoenberger2016colmap} uses it to initialise the camera. On a zoomed Pixel photo, both therefore start from a focal length that is too short by exactly the zoom factor, and Depth Pro, whose metric depth is proportional to the focal length it is given, returns the scene that much too close. The fix is one line: multiply the 35-mm focal length by \texttt{DigitalZoomRatio} when the former equals the phone's unzoomed value. These numbers come from photographs that people chose to upload, not from a random sample of phone use. 

\textbf{Does zoom make real photos come out closer?} We could not establish it. Pixel phones record the autofocus distance (\texttt{SubjectDistance}), a rough metric reference. On 246 Pixel~6 photos (no telephoto lens; 96 zoomed), Depth Pro and MoGe-2 place the image centre 36\% and 45\% closer, relative to the focus distance, in zoomed than in unzoomed photos (log-ratio gap $-0.45$ [$-0.66$, $-0.24$] and $-0.60$ [$-0.83$, $-0.38$]). This did not hold when all phones were pooled, and a preregistered replication on 584 photos from three further Pixel models without a telephoto lens failed: the gap has the predicted sign on Pixel~7 and 3a but the opposite sign on Pixel~4a, for all three models including UniDepthV2, and the pooled gap is $+0.14$ [$-0.02$, $+0.29$] for Depth Pro and $-0.07$ [$-0.21$, $+0.08$] for MoGe-2. The predicted-to-focus ratio itself varies by an order of magnitude between phones (median 1.1--14), so the focus distance is too coarse a reference to measure a $2\times$ effect across scenes that people chose to zoom at. The metadata finding above does not depend on this test.

\subsection{Other content cues move metric scale}
\label{sec:content}

If metric scale is read from content, other changes that leave every depth unchanged should also move it. We ran three such tests, each with a preregistered rule, on the 150 scenes of the GeoNet release.

\textbf{Crop position.} Taking a 75\% crop from the top instead of the bottom of the frame leaves depths unchanged, but the predicted global scale moves by $-15.7\%$ for MoGe-2 (same sign on 90\% of images), $-9.9\%$ for UniDepthV2 (82\%) and $-2.2\%$ for Depth Pro; left versus right crops move it by less than 1.5\%. This is consistent with a learned prior that ties the vertical position in the frame to the camera, although we did not test this mechanism directly.

\textbf{A familiar object.} Pasting one car (240 pixels tall) into an NYUv2 image rescales the depth of the \emph{untouched} pixels by $+10.9\%$ for Depth Pro (same sign on 93\% of images) and $+11.6\%$ for UniDepthV2 (89\%), against $+1.3$ and $+2.2\%$ for a pasted patch with the same pixels scrambled. One object of known size re-anchors the whole scene. We could not tie the size of this shift to how strongly the object's size conflicts with the scene (our preregistered mechanism test failed), so we report it as a descriptive effect.

\textbf{Camera roll.} A $15^\circ$ roll raises AbsRel by $+216\%$ for Depth Pro, $+22\%$ for UniDepthV2 and $+12\%$ for MoGe-2. Roll sensitivity has been reported before~\cite{nugent2025pde}; we include it because it shows the same pattern: the model with the most specialised camera head (Depth Pro) is the most sensitive to a change of camera pose.

%% file: fig/tab_zoom.tex
\begin{table*}[t]
\centering\small
  \caption{\textbf{Metric AbsRel under $2\times$ digital zoom} on all 654 NYUv2 test images (lower is better). Upsampled: crop and resize back to $640{\times}480$, as a phone does. Blur-free: every zoom level rendered at $320{\times}240$ without upsampling. $\Delta$: relative change from $1\times$ to $2\times$; same region: the $1\times$ prediction evaluated only where the $2\times$ crop looks. Oracle: the $2\times$ error after per-image median scaling. Focal ratio: median $f(2\times)/f(1\times)$ of the model's own estimate (ideal 2). True focal: the $2\times$ error when the model is given the crop-adjusted intrinsics. $^\dagger$Without its refinement stage.}
  \label{tab:zoom}
\setlength{\tabcolsep}{4pt}
\begin{tabular}{@{}lccccccccccc@{}}
\toprule
& \multicolumn{3}{c}{upsampled zoom} & \multicolumn{7}{c}{blur-free zoom} \\
\cmidrule(lr){2-4}\cmidrule(l){5-11}
Model & $1\times$ & $2\times$ & $\Delta$ & $1\times$ & $2\times$ & $\Delta$ & $\Delta$ same region & oracle $2\times$ & focal ratio & $2\times$, true focal \\
\midrule
Depth Pro & 0.115 & 0.277 & $+142\%$ & 0.115 & 0.273 & $+136\%$ & $+165\%$ & 0.074 & 1.51 & 0.134 \\
MoGe-2 & 0.098 & 0.104 & $+6\%$ & 0.106 & 0.103 & $-4\%$ & $+7\%$ & 0.056 & 2.07 & 0.092 \\
MoGe-3$^\dagger$ & 0.100 & 0.106 & $+5\%$ & 0.114 & 0.104 & $-8\%$ & $-1\%$ & 0.056 & 2.10 & 0.094 \\
UniDepthV2-S & 0.118 & 0.158 & $+34\%$ & 0.126 & 0.164 & $+30\%$ & $+41\%$ & 0.075 & 1.42 & 0.155 \\
UniDepthV2-L & 0.084 & 0.160 & $+90\%$ & 0.087 & 0.157 & $+81\%$ & $+93\%$ & 0.058 & 1.90 & 0.159 \\
ZoeDepth-NYU & 0.142 & 0.295 & $+108\%$ & 0.162 & 0.281 & $+73\%$ & $+88\%$ & 0.087 & -- & -- \\
DA-V2-Metric-S & 0.219 & 0.398 & $+81\%$ & 0.339 & 0.307 & $-9\%$ & $-6\%$ & 0.106 & -- & -- \\
\bottomrule
\end{tabular}
\end{table*}

%% file: sec/5_discussion.tex
\section{Discussion and limitations}
\label{sec:discussion}

\textbf{What the models learn.} The zero-shot models we tested estimate a camera, but the estimate rarely behaves like a measurement. For Depth Pro it moves by about half of a $2\times$ zoom; for UniDepthV2-L it follows the zoom on NYUv2, but the depth scale drifts the other way; for MoGe-2 and MoGe-3 it follows the zoom on one release of NYUv2 and not on another release of the same scenes. It also moves when the crop moves up or down, and one pasted car rescales a room. A model passing a camera test on one benchmark therefore says little about another image source; the test has to be run on the images a pipeline will see. Such priors are sensible for the photographs these models are trained on, where the camera and the scene are correlated, and they explain why the models are accurate on standard benchmarks. They fail exactly when the camera changes and the scene does not.

\textbf{Is the true focal length an obvious fix?} Less than it sounds, for three reasons. First, these models are built for images without intrinsics, and the true focal length is often missing: a crop in a detection or tracking pipeline carries none, metadata is frequently removed when images are shared or re-encoded, and where it exists, phones record it inconsistently (\cref{sec:wild}). Second, it repairs only one of the three failures. It fixes Depth Pro, does not fix UniDepthV2, and MoGe's failure appears only on other image sources, where no benchmark would flag it. Third, the zoom is visible in the pixels to a geometric calibrator ($r(2)=1.87$ on NYUv2), so the models could in principle infer it. That they do not is a property of the models, not a limit of the input.

\textbf{Practical consequences.} Any pipeline that crops before estimating depth (digital zoom on a phone, a region of interest in a tracker, an aspect-ratio change in video, a tiled high-resolution image) should not trust metric depth from a zero-shot model on the crop. Four rules follow. Estimate depth on the full frame and crop afterwards. When the intrinsics are known, pass the crop-adjusted ones, never the stale ones; this repairs Depth Pro but not UniDepthV2. Read the focal length from EXIF as the 35-mm value times \texttt{DigitalZoomRatio} if the phone did not already include the zoom. Do not substitute a geometric calibrator's focal length: it helps only Depth Pro and costs accuracy on unzoomed images. For models that cannot take intrinsics, a known zoom can be undone by placing the shrunken image on a canvas of the original field of view, which helps ZoeDepth and DA-V2 but not the camera-inferring models, or by their power law, if its exponent is measured on representative images.

\textbf{Limitations.} The zoom effect is clear indoors and on KITTI street images; on DIODE outdoor we found almost none, partly because the models are already far off there, and KITTI has one camera. The content-cue tests ran only on 150 scenes of the second NYUv2 release. Our zoom omits lens distortion, depth of field and phone processing, and a phone test against autofocus distance was inconclusive. That the zoom is recoverable from pixels rests on one calibrator, for line-rich indoor scenes. The content-cue effects are consistent but modest. We do not retrain, so whether zoom augmentation removes the failure is open.

\textbf{Conclusion.} Zoom changes only the camera, yet most zero-shot metric depth models move the scene: they read scale from content.

%% file: sec/llm_statement.tex
\section*{LLM Usage Statement}
We used Claude (Anthropic), a large language model, through its coding assistant Claude Code. For ideation, it proposed and screened candidate research questions and searched and summarised related work; the authors chose which ideas to pursue and directed the work. It was used extensively to write and run the experiment and analysis code (including the preregistered tests), to write the plotting code for the figures, and to draft and edit the text. The authors take full responsibility for the content.